\documentclass[lettersize,journal]{IEEEtran}
\usepackage{amsmath,amsfonts}
\usepackage{algorithmic}
\usepackage{algorithm}
\usepackage{array}
\usepackage[caption=false,font=normalsize,labelfont=sf,textfont=sf]{subfig}
\usepackage{textcomp}
\usepackage{stfloats}
\usepackage{url}
\usepackage{verbatim}
\usepackage{graphicx}
\usepackage{cite}
\usepackage{tabularx}
\usepackage{array}
\usepackage{pifont}
\usepackage{hyperref}
\usepackage{xcolor}
\usepackage[normalem]{ulem}
\usepackage{soul}
\setstcolor{red}
\soulregister{\textit}{1}
\sethlcolor{yellow}
\soulregister{\mathrm}{1}
\soulregister{\Delta}{1}
\usepackage{makecell}
\begin{document}

\title{ReTBiLa: A Novel Resting-to-Task EEG Signals Prediction Framework with Bidirectional Decoupling and Latent Guiding for Early Detection of
  Subclinical Depression}

\author{Shangen~Han, Wanying~Yang, Jinhong~Ding, Cheng~He, Jing~Ju, Zeyu~Du, and~Likun~Xia
  \thanks{This work is supported by the Beijing Natural Science Foundation under Grant 4242033. (Shangen Han, Wanying Yang, and Jinhong Ding contributed equally to this work) (Corresponding author: Likun Xia, e-mail: xlk@cnu.edu.cn)}%
  \thanks{Shangen Han, Wanying Yang, and Likun Xia are with the Laboratory of Neural Computing and Intelligent Perception, College of Information Engineering, Capital Normal University, Beijing 100048, China.}%
  \thanks{Jing Ju and Zeyu Du are with the School of Artificial Intelligence, Capital Normal University, Beijing 100048, China.}%
  \thanks{Jinhong Ding is with the School of Psychology, Capital Normal University, Beijing 100048, China.}%
  \thanks{Cheng He is with the School of Computer and Communication Engineering, University of Science and Technology Beijing, Beijing 100083, China.}}

\markboth{}{}


\maketitle

\begin{abstract}
  Depression is a persistent, difficult-to-treat public health threat. Early detection of subclinical or subthreshold depression (SD) is critical to prevent progression to major depressive disorder. Compared with wrist-worn wearables, EEG has greater clinical value because it directly reflects brain function. Task-state EEG reveals task-related brain regions but requires time-consuming tasks, making it impractical for rapid, large-scale screening. Resting-state EEG (rs-EEG) is easier and faster to acquire, especially for people with early depressive symptoms who lack motivation for lengthy tasks. Crucially, rs-EEG captures spontaneous neural activity and whole-brain dynamics, theoretically encompassing neural substrates of potential task states. However, extracting task-specific information from rs-EEG remains challenging due to (1) limited understanding of resting--task EEG relationships and (2) lack of effective guidance for feature extraction from rs-EEG-generated task-related signals. To address this, we propose ReTBiLa, a framework for mining task-related features from rs-EEG for early SD detection. Two modules: Bidirectional Decoupled Conditional Diffusion (BDCD) and Wavelet-Riemannian Feature Extraction (WRFE). BDCD disentangles and aligns resting- and task-state features via bidirectional diffusion, generating task-state-informed EEG from rs-EEG. WRFE uses wavelet convolution and Riemannian manifolds to capture dynamic temporal patterns and functional connectivity from generated signals. These modules enable effective feature learning from rs-EEG, improving generalizability and accuracy. In five-fold cross-validation on four datasets, ReTBiLa achieves 52.29\% accuracy in multiclass classification, outperforming state-of-the-art methods by 16.72\%. Leave-one-subject-out and visual analyses confirm robust cross-subject capability and the value of task-state features for guiding depression-level prediction from rs-EEG. Results highlight ReTBiLa's potential for SD screening and prevention.
\end{abstract}

\begin{IEEEkeywords}
  Conditional denoising diffusion probabilistic model, resting-state electroencephalogram, Riemannian manifold, subclinical/subthreshold depression (SD), Attention mechanism.
\end{IEEEkeywords}

\section{Introduction}
\IEEEPARstart{I}{n}
recent years, depression has emerged a major global public health concern. Subclinical/Subthreshold depression (SD), regarded as an early and potentially reversible stage of the disorder, can greatly benefit from timely detection to prevent its progression \cite{ref1}. Existing studies predominantly rely on questionnaire-based assessments to evaluate SD, such as the Hamilton Depression Rating Scale \cite{ref2} and the Perceived Stress Scale (PSS) \cite{ref3}, which are prone to response bias and subjective results, and also time consuming, resulting in poor effectiveness of early detection and intervention. Although current real-time monitoring systems, such as bracelets \cite{ref4} using electrocardiograms (ECGs) and pulse signals, can effectively track psychological/mental stress, they are not well-suited for detecting SD \cite{ref5}. Electroencephalogram (EEG) is among the most common modalities for mental stress measurement due to their noninvasive configuration, low cost, high mobility, and high temporal resolution \cite{ref6}. EEG can be obtained under resting or task-related experimental conditions, i.e., resting-state EEG (rs-EEG), task-state EEG (ts-EEG). Comparatively, ts-EEG provides significant, task-specific information about mental function, whereas rs-EEG is readily accessible and reflects intrinsic neural dynamics. This raises a critical question: Can we leverage the high accessibility of rs-EEG while retaining the task-specific discriminability of ts-EEG for clinical detection? From a practical perspective, the use of rs-EEG offers substantial advantages for large-scale screening. Using the Montreal Imaging Stress Task (MIST) paradigm as an example, acquiring ts-EEG requires subjects to complete approximately 20 minutes of mental arithmetic tasks, whereas rs-EEG recording takes only about 5 minutes under resting conditions \cite{ref7}. Consequently, a detection framework relying solely on rs-EEG can reduce acquisition time by roughly 75\% while eliminating the need for complex task execution. These advantages are particularly valuable for community-based screening and clinical assessments. Therefore, if task-related neural information can be effectively inferred from rs-EEG, it would provide a highly efficient and scalable solution for early SD detection. Recent studies have attempted to utilize rs-EEG for SD detection. For instance, Ghiasi et al. \cite{ref8} used spectral and functional connectivity features derived from rs-EEG. However, they solely relied on resting-state characteristics and failed to extract sufficient task-related stress features, which are crucial for revealing the abnormal stress response patterns inherent in SD. To the best of our knowledge, limited research has successfully predicted SD severity levels using rs-EEG alone, primarily due to two issues: (1) the underlying mapping between rs-EEG and ts-EEG remains poorly understood, making it difficult to effectively extract task-related information from rs-EEG; and (2) the absence of effective guidance for feature extraction from generated ts-EEG often leads to unstable and non-specific features, thereby limiting prediction performance.

To address issue (1), we draw inspiration from energy transformation processes \cite{ref9} observed in nature, as illustrated in Fig 1. The state of a leopard poised to strike upon detecting its prey (potential energy) can be considered as the rs-EEG, whereas the moment the leopard launches into pursuit (kinetic energy) corresponds to the ts-EEG as shown in Figure 1 (a). Based on this analogy, we hypothesize that rs-EEG contains latent task-related potentials that can be activated. We propose using ts-EEG to guide the extraction of latent features from rs-EEG, i.e., decoupling specific task-state related EEG signals (Fig. 1 (b)). To accurately predict the SD/stress level and evaluate the generative model, effective and sufficient task-related EEG features are required. To solve issue (2), we analyze EEG data and found that across different stress levels, the whole brain exhibits more pronounced differences in the covariance matrix of ts-EEG, which is illustrated in Fig. 1 (c).
\begin{figure*}[t]
  \centering
  \includegraphics[width=0.7\textwidth]{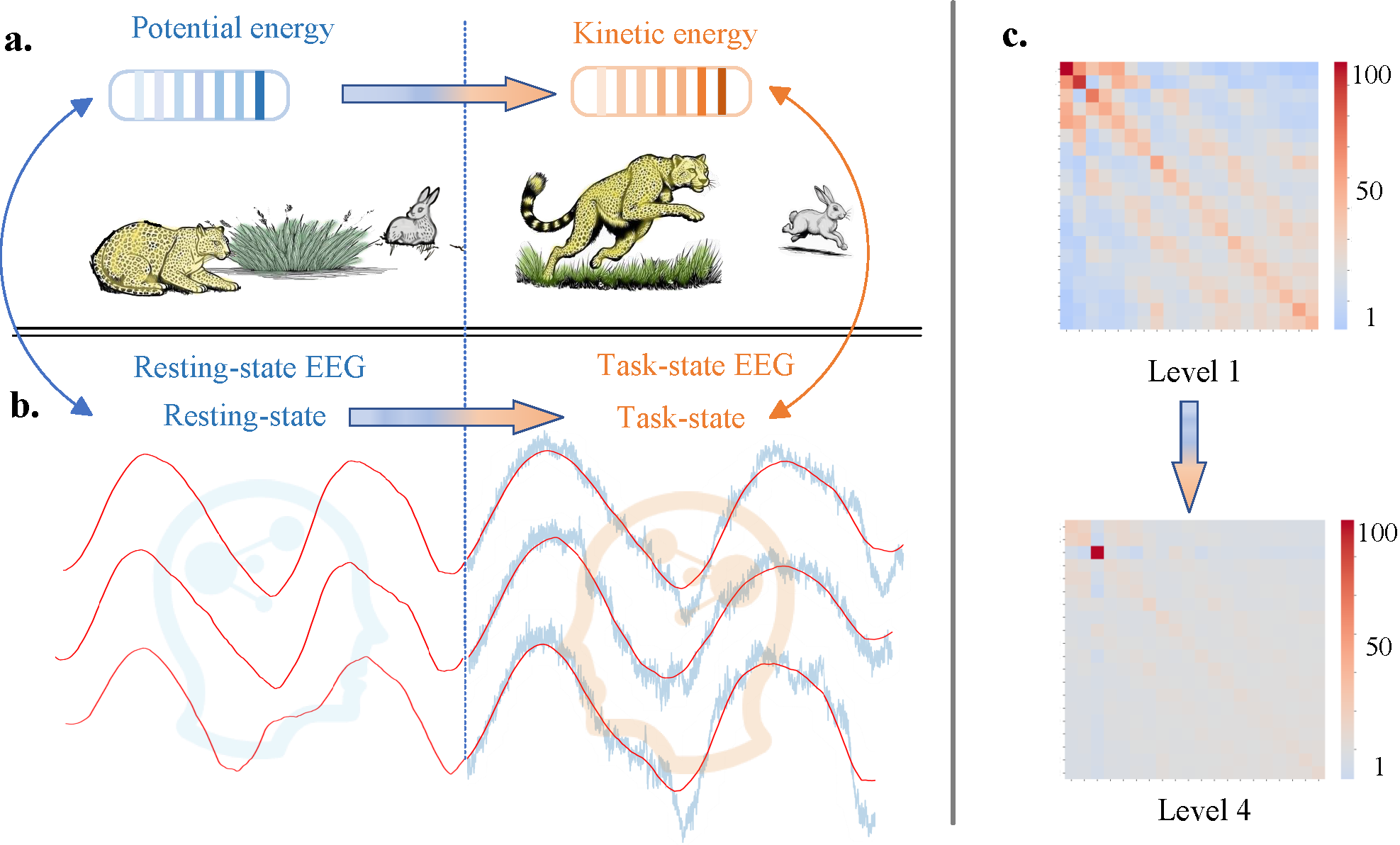}
  \caption{Nature-inspired analogy between energy states and EEG dynamics. (a) A leopard crouching in the grass appears still, yet its body is tense and alert—ready to strike. This reflects a shift from potential to kinetic energy. (b) Similarly, rs-EEG is considered as a latent preparatory state, i.e., while no task is present, the brain remains poised to respond. When the brain is stimulated, rs-EEG rapidly transition to ts-EEG. (c) By visualizing the covariance matrix, a transition of the brain from a resting state to an activated state under stress stimulation is revealed, demonstrating the transformation of neural activity from potential energy to actual energy.}
  \label{figure1}
\end{figure*}
Therefore, we propose a novel framework termed ReTBiLa to detect SD level, which performs Resting-state to ts-EEG generation and specific task-state prediction using a diffusion-based model. It includes two modules: (1) a Bidirectional Decoupled Conditional Diffusion (BDCD) module, which integrates a bidirectional decoupling mechanism into a diffusion model to disentangle rs-EEG and ts-EEG features, thereby uncovering their latent relationships to generate task-state-informed EEG signals; (2) a Wavelet-Riemann Feature Extraction (WRFE) module, which combines wavelet convolution with Riemannian manifold to capture dynamic temporal features and functional connectivity from the generated ts-EEG to predict current SD/stress levels. The main contributions of this paper are as follows.

(1) Inspired by energy transformation processes observed in nature, this work proposes to generate latent ts-EEG from rs-EEG. To the best of our knowledge, we are the first to emphasize the importance of identifying latent task-related neural activity within rs-EEG for SD detection, providing a novel perspective for early psychiatric screening.

(2) We propose a novel diffusion-based detection framework named ReTBiLa, consisting of the BDCD and WRFE modules. The BDCD module decouples rs-EEG and ts-EEG features to guide the diffusion model in effectively capturing latent task-related neural patterns embedded in resting states.

(3) Building on the ts-EEG signals generated by BDCD, the WRFE module integrates wavelet convolution and Riemannian manifolds to extract spatiotemporal features. Furthermore, to achieve high-quality supervised training, we propose a label conversion mechanism that converts scores from the Adolescent Life Events Scale, effectively ensuring category balance and improving the model’s generalization ability.
\begin{figure*}[t]
  \centering
  \includegraphics[width=0.9\textwidth]{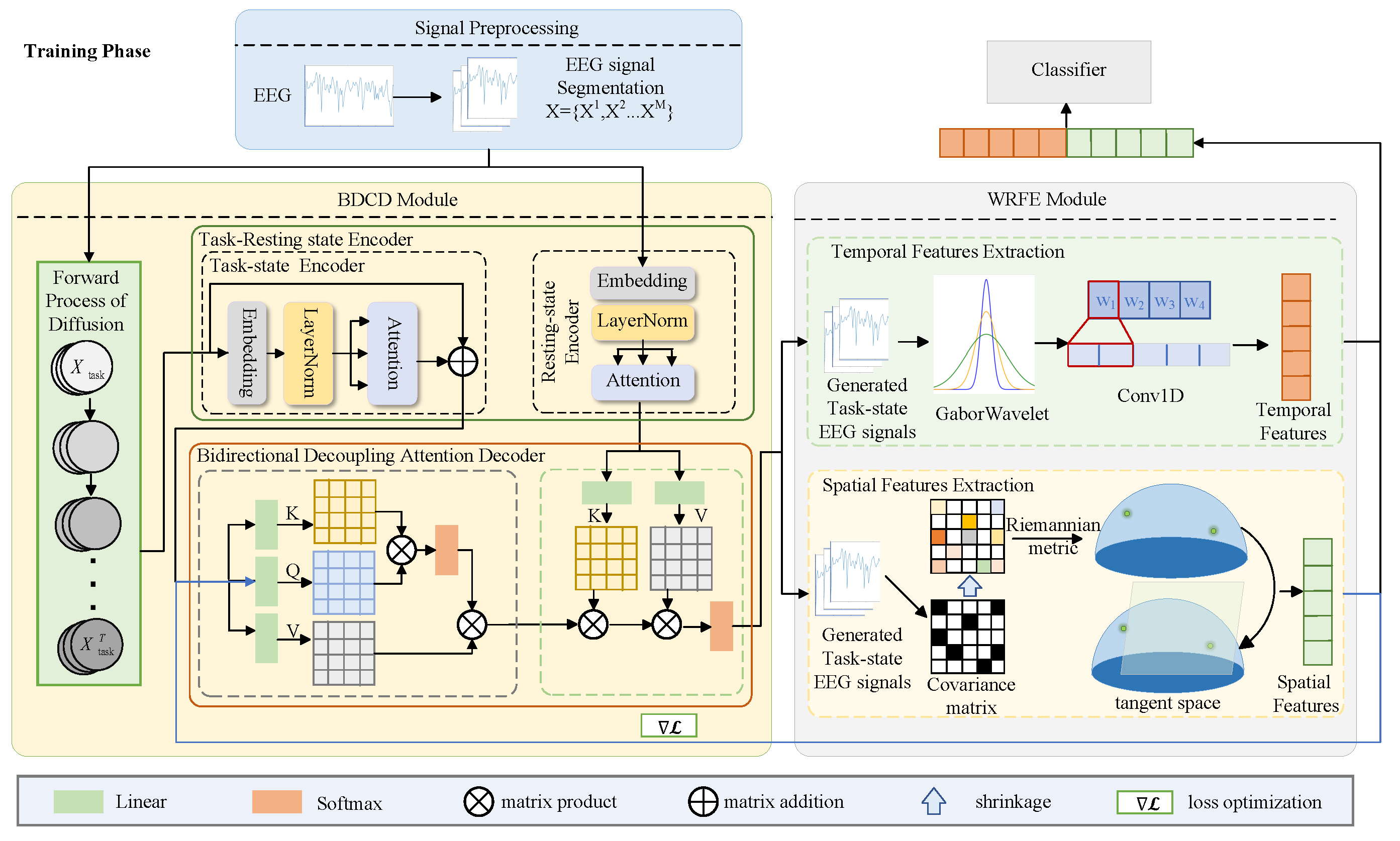}
  \caption{The Structural diagram of ReTBiLa. It consists of three phases: (1) Signal Preprocessing stage removes noise from EEG signals and segments them into slices; (2) the BDCD module based on Diffusion-like model structure captures the dynamic correlation between rs-EEG and task-state of EEG signals to synthesize task-state of the signals; (3) the WRFE module extracts both the temporal and spatial features of EEG signals for SD detection.}
  \label{figure2}
\end{figure*}
\section{Related Work}
\subsection{Various Detection Techniques based on rs-EEG for SD and Depression}
Rs-EEG signals reflect spontaneous neural activity of the brain and have drawn increasing attention in recent years for detection of SD and major depression \cite{ref8,ref10,ref11,ref12,ref13}. Yan et al. \cite{ref10} calculated the differences in rs-EEG signals between major depression patients and healthy controls. Their results verified the importance of rs-EEG in the detection of major depression. To improve detection efficiency, Chen et al. \cite{ref11} optimized the detection process by extracting dynamic functional connectivity and global power features from rs-EEG, which were then fed into a support vector machine (SVM) classifier to achieve detection of major depression. Cao et al. \cite{ref12} analyzed rs-EEG signals and found significant alterations in large-scale brain network dynamics between SD patients and healthy controls. Similarly, Ghiasi et al. \cite{ref8} proposed an SVM-based classification model that extracted spectral features from rs-EEG signals to detect SD. However, their methodologies focus on only rs-EEG and overlook the guiding role of ts-EEG. Studies have shown that the dynamic changes in EEG signals from the resting state to task state reflect neural activity differences associated with the severity of depression, which suggests that ts-EEG can reveal task-related information hidden within rs-EEG \cite{ref13}. Therefore, it is important to explore task-related information from rs-EEG signals for detection of SD.

\subsection{Feature Extraction of EEG Signals based on Diffusion Models}
Diffusion models are adept at probabilistic modeling and exhibit strong training stability, which give significant attention to signal generation across multiple domains, including image synthesis \cite{ref14,ref15}, style transfer \cite{ref16}, and EEG signals generation \cite{ref17,ref18,ref19}. For instance, Zhong et al. \cite{ref17} directly applied conventional denoising diffusion models to generate multi-channel EEG signals. However, this approach overlooked the long-range temporal dependencies and the underlying electrode topology of EEG signals, thereby hindering the model’s capacity to effectively capture their intrinsic temporal dynamics and spatial features. This can be improved by converting the multi-channel signals into images, thus enabling the diffusion model to learn spatial correlations across channels more comprehensively \cite{ref18}. Nevertheless, a fundamental challenge arises from the inherently dynamic nature of EEG signals; converting them into static images inevitably results in the loss of crucial long-range temporal dependencies. A promising solution is to replace the U-Net with a Transformer-based architecture \cite{ref19}. By leveraging its temporal attention mechanism, the Transformer can dynamically focus on and model these long-range dependencies within the EEG signals. Different from conventional generative models, we are inspired by style transfer and propose a new generative approach to extract latent task-related information from rs-EEG and reconstruct the ts-EEG. In the field of image transformation, style transfer is typically achieved by using text to guide the conversion of an image into a style consistent with the textual description. Similarly, in the study, we draw inspiration from this concept by using ts-EEG signals as guidance to extract latent task-related features from rs-EEG signals. Clinical studies have shown that patients with SD exhibit significant alterations in functional connectivity across multiple brain regions during the resting state, particularly in task-related areas \cite{ref20}. Therefore, a diffusion-based generative framework designed to capture task-relevant latent information from rs-EEG may provide a powerful tool for elucidating the neural substrates associated with SD.
\section{Methodology}
In this section, we introduce the proposed multiclass classification framework, termed ReTBiLa. The overall architecture, as illustrated in Fig. 2, consists of three sequential phases: signal preprocessing, a BDCD (Bidirectional Decoupled Conditional Diffusion) module, and a WRFE (Wavelet-Riemannian Feature Extraction) module. The signal preprocessing phase provides clean and reliable EEG signals. The BDCD module then extracts latent features from these signals to generate high-fidelity, task-state-related EEG signals. Finally, the WRFE module extracts discriminative temporal and spatial features from the generated signals to produce the final stress level classification.
\subsection{Data Preprocessing}
Raw EEG signals were initially processed using a 50 Hz notch filter to remove power-line interference, followed by a low-pass filter to suppress high-frequency noise. The filtered signals are then down-sampled to 250 Hz, a process that retains the primary neural oscillation bands while reducing data dimensionality and improving computational efficiency. Next, Independent Component Analysis (ICA) is employed to identify and remove ocular and muscular artifacts. Finally, to create individual samples, the continuous EEG signals, denoted as $S_{L}^{U}$, (where $U$ denotes the number of subjects and $L$ is the signal length), are segmented into non-overlapping epochs. Each epoch is denoted as $X = \{ X_{\text{task}}, X_{\text{rest}} \} \in \mathbb{R}^{l \times d}$, where $d$ represents the number of channels, and $l$ denotes the length of each slice. Our experiment demonstrates that optimal performance is achieved when $l$ is set to 1 second (s). In the MIST paradigm, an initial resting-state block is recorded at the beginning of each session, followed by continuous task-state recordings across Level 1 to Level 4. No resting segments are inserted between different task difficulty levels. $X_{rest}$ is extracted from the initial resting-state recording, and $X_{task}$ is obtained from the subsequent continuous multi-level task-state recordings. During BDCD training, $X_{task}$ and $X_{rest}$ are paired through cross-subject random pairing. The architecture of the proposed network is shown in Table I.
\begin{table}[t]
  \caption{Architecture of the ReTBiLa}
  \label{tab:retbila}
  \centering
  \renewcommand{\arraystretch}{1.2}
  \setlength{\tabcolsep}{3pt}
  \begin{tabular}{
    >{\centering\arraybackslash}m{2.8cm}|
    >{\centering\arraybackslash}m{3.6cm}|
    >{\centering\arraybackslash}m{2.0cm}
    }
    \hline
    \textbf{Layer}              & \textbf{Module}                                                    & \textbf{Output Size}  \\
    \hline
    Input                       & --                                                                 & $l \times d$          \\
    \hline
    Forward Diffusion Process   & Markov Process                                                     & $l \times d$          \\
    \hline
    Task--Resting State Encoder
                                & Embedding \newline AdaLayerNorm \newline Full Attention
                                & $l \times D$                                                                               \\
    \hline
    Bidirectional Decoupling Attention Decoder
                                & Full Attention \newline Cross Attention
                                & $l \times D$                                                                               \\
    \hline
    Output Reconstruction       & Conv1D                                                             & $l \times d$          \\
    \hline
    Temporal Feature Extraction & Wavelet Convolution                                                & $F \times d \times l$ \\
    \hline
    Spatial Feature Extraction
                                & SPD Layer \newline Project Layer \newline Upper-Triangular Mapping
                                & $\dfrac{d(d+1)}{2}$                                                                        \\
    \hline
    Classifier                  & Softmax                                                            & $1 \times m$          \\
    \hline
  \end{tabular}
\end{table}

\subsection{EEG Synthesis by BDCD module}
This module on the basis of diffusion model consists of three components: a Forward Diffusion Process, a Task-Resting Encoder, and a Bidirectional Decoupling Attention Decoder. First, noise is progressively added to the sliced ts-EEG signals through a forward diffusion process. The noised signals, along with the corresponding rs-EEG signals, are then fed into the Task-Resting state Encoder to extract domain-invariant latent features. Finally, these latent features are calibrated and refined by the Bidirectional Decoupling Attention Decoder, and the output is passed through a Conv1D to reconstruct the ts-EEG signals.

1) {\tt{Forward Diffusion Process.}} In the forward process of diffusion, Gaussian noise is iteratively added to the clean ts-EEG signals $X_{\text{task}} \in \mathbb{R}^{l \times d}$ over $T$ time steps, until they asymptotically converge to an isotropic Gaussian distribution, denoted as $X_{\text{task}}^{T}$. This process is formulated as a Markov chain:
\begin{equation}
  X_{\text{task}}^{T}
  =
  \sqrt{\bar{\alpha}_{t}}\, X_{\text{task}}
  +
  \sqrt{1-\bar{\alpha}_{t}}\, \epsilon,
  \quad
  X_{\text{task}}^{T} \in \mathbb{R}^{l \times d}
\end{equation}
where $\alpha_t = 1 - \beta_t$ and $\bar{\alpha}_t = \prod_{i=1}^{T} \alpha_i$, the noise schedule $\beta_t \in (0, 1)$ is a series of scalars gradually increasing over the time step $t$, satisfying $0 < \beta_1 < \beta_2 < \cdots < \beta_T < 1$. Based on established practices and our empirical analysis, we set the total number of time steps to $T=1000$.

2) {\tt{Task-Resting state Encoder.}} Task-Resting Encoder includes a Task-state Encoder and a Resting-state Encoder, which are designed to map $X_{\text{task}}^{T}$ and $X_{\text{rest}} \in \mathbb{R}^{l \times d}$ into a shared space, disentangling subject-specific noise while preserving task-related components, thereby effectively mitigating inter-subject specificity. This process is represented as follows. First, the time step $t$ is converted into a feature vector that can be utilized by the synthesis process, where $D$ denotes the embedding dimension and $i$ is the index of embedding dimension.
\begin{equation}
  \label{eq:time_embedding}
  \mathbf{t}_{\text{emb}}(i)
  =
  \begin{cases}
    \sin\!\left(\dfrac{t}{10000^{\,2i/D}}\right), & i \text{ is even} \\
    \cos\!\left(\dfrac{t}{10000^{\,2i/D}}\right), & i \text{ is odd}
  \end{cases}
\end{equation}

Then, adaptive layer normalization is applied to both inputs, conditioned on the $t_{\text{emb}}$:
\begin{equation}
  \bar{X}_{\text{task}}^{T}
  =
  \frac{X_{\text{task}}^{T} - \mu\!\left(X_{\text{task}}^{T}\right)}
  {\sigma\!\left(X_{\text{task}}^{T}\right)}
  \cdot \gamma\!\left(t_{\text{emb}}\right)
  + \rho\!\left(t_{\text{emb}}\right),
  \quad
  \bar{X}_{\text{task}}^{T} \in \mathbb{R}^{l \times D}
\end{equation}
\begin{equation}
  \bar{X}_{\text{rest}}
  =
  \frac{X_{\text{rest}} - \mu\!\left(X_{\text{rest}}\right)}
  {\sigma\!\left(X_{\text{rest}}\right)}
  \cdot \gamma\!\left(t_{\text{emb}}\right)
  + \rho\!\left(t_{\text{emb}}\right),
  \quad
  \bar{X}_{\text{rest}} \in \mathbb{R}^{l \times D}
\end{equation}
where $\gamma(t_{\text{emb}}),\ \rho(t_{\text{emb}})$ are learnable scaling and shifting parameters, determined by $t_{\text{emb}}$. Next, a full attention mechanism is applied to capture long-range dependencies within each signal. The attention weights are computed as:
\begin{equation}
  A_{\text{task}}^{i}
  =
  \frac{\exp\!\left(\bar{X}_{\text{task}}^{T} a_{i}\right)}
  {\sum_{i=1}^{l} \exp\!\left(\bar{X}_{\text{task}}^{T} a_{i}\right)},
  \quad
  A_{\text{task}}^{i} \in \mathbb{R}^{l \times D}
\end{equation}
\begin{equation}
  A_{\text{rest}}^{i}
  =
  \frac{\exp\!\left(\bar{X}_{\text{rest}}\, a_{i}\right)}
  {\sum_{i=1}^{l} \exp\!\left(\bar{X}_{\text{rest}}\, a_{i}\right)},
  \quad
  A_{\text{rest}}^{i} \in \mathbb{R}^{l \times D}
\end{equation}
where $a_i$ denotes an attention weighted of the $i^{th}$ EEG temporal slice, $A_{\text{task}}^{i}$ and $A_{\text{rest}}^{i}$ are the resulting attention matrices. These attention matrices are then used to compute weighted sums of the normalized features, yielding the final latent features for the shared space $h_{task}$ and $h_{rest}$ for exploring relationship between ts-EEG and rs-EEG.
\begin{equation}
  h_{\text{task}}
  =
  \sum_{i=1}^{l}
  A_{\text{task}}^{i}\, \bar{X}_{\text{task}}^{T},
  \quad
  h_{\text{task}} \in \mathbb{R}^{l \times D}
\end{equation}
\begin{equation}
  h_{\text{rest}}
  =
  \sum_{i=1}^{l}
  A_{\text{rest}}^{i}\, \bar{X}_{\text{rest}},
  \quad
  h_{\text{rest}} \in \mathbb{R}^{l \times D}
\end{equation}

3) {\tt{Bidirectional Decoupling Attention Decoder.}} The Bidirectional Decoupling Attention Decoder employs FullAttention and Cross-Attention layers to refine the latent features. Initially, the task-state features $h_{task}$ are fed into the FullAttention to capture complex intra-pattern dependencies and produce a refined representation $H_{task}$. The FullAttention layer is selected for its proven ability to model diverse temporal relationships simultaneously. The process is defined as:
\begin{equation}
  A_{\text{task}}
  =
  \frac{\exp\!\left(h_{\text{task}} a_{i}\right)}
  {\sum_{i=1}^{l} \exp\!\left(h_{\text{task}} a_{i}\right)},
  \quad
  A_{\text{task}} \in \mathbb{R}^{l \times l}
\end{equation}
\begin{equation}
  H_{\text{task}}
  =
  \sum_{i=1}^{l}
  A_{\text{task}}\, V_{\text{task}},
  \quad
  H_{\text{task}} \in \mathbb{R}^{l \times D}
\end{equation}
where $a_i$ denotes an attention weighted of the $i^{th}$ EEG temporal slice, and $V_{\text{task}} \in \mathbb{R}^{l \times D}$ is value vector of ts-EEG. Subsequently, a cross-attention layer is used to decouple task-relevant information with resting-state features $h_{rest}$. This allows the model to extract task-relevant information from the resting-state data. The process is illustrated below:
\begin{align*}
  Q_{\text{rest}} & = H_{\text{task}} W_{Q}, \\
  K_{\text{rest}} & = h_{\text{rest}} W_{K},
\end{align*}
\begin{equation}
  V_{\text{rest}} = h_{\text{rest}} W_{V}, \quad
  Q_{\text{rest}}, K_{\text{rest}}, V_{\text{rest}} \in \mathbb{R}^{l \times \frac{D}{n_{\text{head}}}}
\end{equation}
\begin{equation}
  A_{\mathrm{rest}} =
  \frac{
    \exp\Big( Q K_{\mathrm{rest}} / \sqrt{d} \Big)
  }{
    \sum_{i=1}^{l} \exp\Big( Q K_{\mathrm{rest}} / \sqrt{d} \Big)
  }, \quad
  A_{\mathrm{rest}} \in \mathbb{R}^{l \times l}
  \label{eq:attention_rest}
\end{equation}
\begin{equation}
  H_{\mathrm{rest}} = \sum_{i=1}^{l} A_{\mathrm{rest}} \, V_{\mathrm{rest}}, \quad
  H_{\mathrm{rest}} \in \mathbb{R}^{l \times D}
  \label{eq:attention_output_rest}
\end{equation}
where $W_Q,\; W_K,\; W_V \in \mathbb{R}^{D \times D}$ represent learnable projection matrixes for the Query, Key, and Value, $n_{head}$ is the number of attention heads, $A_{rest}$ represents the calibrated attention weights and $H_{rest}$ denotes the calibrated features. Finally, the task-relevant feature $H_{rest}$ is passed through the Conv1d layer to reconstruct ts-EEG signal, $\hat{X}_{\text{task}} \in \mathbb{R}^{l \times d}$.

The loss $L_{BDCD}$ of BDCD module combines the reconstruction loss $L_{recon}$ and the multi-dimensional covariance loss. It is defined as:
\begin{equation}
  L_{\mathrm{BDCD}} = L_{\mathrm{recon}} + L_{\mathrm{cov}}
  \label{eq:bdcd_loss}
\end{equation}
\begin{equation}
  L_{\mathrm{recon}} = \mathbb{E}_{t, \epsilon} \left[ \left\| X_{\mathrm{task}} - \epsilon_\theta \big(X_{\mathrm{task}}, X_{\mathrm{rest}}, t \big) \right\|^2 \right]
  \label{eq:recon_loss}
\end{equation}
\begin{equation}
  L_{\mathrm{cov}} = \frac{1}{M} \sum_{i=1}^{M} \sum_{j=1}^{d}
  \left\| C^{(i,j)} - \hat{C}^{(i,j)} \right\|_F
  \label{eq:cov_loss}
\end{equation}
where $L_{recon}$ is the mean-squared error between the reconstructed ts-EEG and real ts-EEG $X_{task}$, $\epsilon_\theta$ denotes the denoising process, thus $\epsilon_\theta(X_{\mathrm{task}}, X_{\mathrm{rest}}, t)$ represents the result $\hat{X}_{\mathrm{task}}$ from BDCD module. $L_{cov}$ is the multi-dimensional covariance loss, $M$ is the number of EEG sample. $C^{(i,j)} \in \mathbb{R}^{d \times d}$ represents the covariance matrix of ts-EEG and $\hat{C}^{(i,j)} \in \mathbb{R}^{d \times d}$ represents the covariance matrix of reconstructed ts-EEG. And $\|\cdot\|_F$ represents the Frobenius norm. Note that the reconstruction loss does not aim to reconstruct the exact waveform of paired task-state segments. Instead, it guides the model to capture the overall statistical distribution shift from resting-state EEG to task-state EEG.
\subsection{SD Detection by WRFE module}
The module is designed with a dual-branch structure, comprising a Temporal Feature Extraction branch and a Spatial Feature Extraction branch. They operate in parallel to extract temporal and spatial features, from the input EEG signals. Subsequently, the extracted features are fused by a fully connected layer, which yields the final SD level prediction.

1) {\tt{Temporal Feature Extraction via Gabor Wavelet Convolution.}} Unlike the conventional convolution kernels with fixed shapes, the Gabor wavelet convolution adaptively adjusts its filter shape in the time domain. This adaptability allows for more effective extraction of the multi-band characteristics from the generated ts-EEG. The Gabor wavelet is chosen as the convolution kernel due to its proven efficacy in capturing EEG’s multi-band features. It is mathematically defined as:
\begin{equation}
  \begin{aligned}
    \psi_f(u; f, \omega) & = \exp\Big(-\frac{u^2}{2 \omega^2}\Big) \cdot \exp(2 \pi i f u), \\
    \psi_f(u; f, \omega) & \in \mathbb{R}^{d \times l \times F}
  \end{aligned}
  \label{eq:gabor_wavelet}
\end{equation}
where $f$ and $\omega$ represent the learnable center frequency and temporal width accordingly, and $u$ is the time coordinate of Gabor kernel, respectively. The temporal feature, $G_{temp}$, is obtained by convolving $\hat{X}_{\mathrm{task}}$ with the Gabor wavelet kernel $\psi_f$.
\begin{equation}
  \begin{aligned}
    G_{\mathrm{temp}} & = \mathrm{conv}(\hat{X}_{\mathrm{task}}, \psi_f)
    = \int_{-\infty}^{+\infty} \hat{X}_{\mathrm{task}} \, \psi_f \, \mathrm{d}u, \\
    G_{\mathrm{temp}} & \in \mathbb{R}^{F \times d \times l}
  \end{aligned}
  \label{eq:temp_conv}
\end{equation}

2) {\tt{Spatial Feature Extraction based on Riemannian Manifold Learning.}} To preserve the intrinsic spatial topography of EEG channels, which is often disrupted when processing in Euclidean space, we map the generated ts-EEG signals onto a Riemannian manifold. Firstly, we compute the covariance matrix for each sample in $\hat{X}_{task}$ using a covariance pooling layer. This matrix, $C_i$ for $i=1,...,M$, captures the linear relationships between EEG channels and is calculated as below, where $M$ is the number of sample.
\begin{equation}
  C_{i=1}^{M} = \frac{1}{l-1} \, \hat{X}_{\mathrm{task}}^{\,T} \, \hat{X}_{\mathrm{task}},
  \quad
  C_{i=1}^{M} \in \mathbb{R}^{d \times d}
  \label{eq:cov_sample}
\end{equation}

While the theoretical covariance matrix of EEG signals is symmetric positive definite (SPD), empirical estimates are often only positive semi-definite due to noise. To ensure the matrix lies on the SPD manifold, we apply regularization via shrinkage.
\begin{equation}
  C_{\mathrm{SPD}} = (1-\lambda) \, C_{i=1}^{M} + \lambda I,
  \quad
  C_{\mathrm{SPD}} \in \mathbb{R}^{d \times d}
  \label{eq:spd_cov}
\end{equation}

Here, $\lambda$ is an optimal shrinkage coefficient automatically determined by the unbiased estimator \cite{ref21}. EEG signals are susceptible to linear distortions caused by variability in electrode placement and individual scalp conductivity. To achieve robustness against such inter-subject and inter-session variability, we employ the affine-invariant Riemannian metric. We first compute a reference point $C_{\mathrm{ref}} \in \mathbb{R}^{d \times d}$, on the manifold, which serves as the geometric center for the dataset. The tangent space at $C_{ref}$ provides a local Euclidean approximation of the manifold. Each SPD matrix $C_{SPD}$ is then mapped into tangent space using the Riemannian logarithm map, where $log()$ denotes the matrix logarithm. The resulting tangent space feature $S$ is a symmetric matrix.
\begin{equation}
  S = C_{\mathrm{ref}}^{1/2} \,
  \log \Big( C_{\mathrm{ref}}^{-1/2} \, C_{\mathrm{SPD}} \, C_{\mathrm{ref}}^{-1/2} \Big) \,
  C_{\mathrm{ref}}^{1/2},
  \quad
  S \in \mathbb{R}^{d \times d}
  \label{eq:log_map}
\end{equation}

To eliminate redundancy and form a compact feature vector, we vectorize its upper triangular part, where $G_{spat}$ represents the final Riemannian spatial feature vector.
\begin{equation}
  G_{\mathrm{spat}} = \mathrm{vech}(S),
  \quad
  G_{\mathrm{spat}} \in \mathbb{R}^{d \times \frac{d+1}{2}}
  \label{eq:spatial_feature}
\end{equation}

Subsequently, the temporal feature $G_{temp}$ and spatial features $G_{spat}$ are concatenated and fed into a Softmax layer to produce the final SD level $P$.

3) {\tt{Model Optimization.}} To address the issue of data imbalance during model training, we introduce a label conversion mechanism \cite{ref22}. Psychologically, the Adolescent Life Events Scale reflects an individual's cumulative exposure to chronic stressors, whereas the MIST elicits acute stress-related cognitive and emotional responses. Since chronic stress exposure is closely associated with stress vulnerability and altered stress reactivity, the combination of MIST-based EEG responses and life-event-derived stress labels provides a theoretically and clinically meaningful framework for stress-level assessment \cite{ref23}. The label generation consists of the following steps:

(a) Calculate score using Eq. (23) for each subject $q_{U}$ based on Adolescent Life Events Scale. This scale consists of 27 items, and the impact of each item is rated on five levels: no effect, mild, moderate, severe and extremely severe, corresponding to scores of 1, 2, 3, 4 and 5, respectively. The norm of Adolescent Life Events Scale is 33 \cite{ref24}. Subjects with scores higher than 33 have greater levels of stress, whereas those with scores below 33 exhibit relatively lower stress levels vulnerability, whereas those with scores below 33 exhibit relatively lower levels.
\begin{equation}
  q_U = 1 \cdot q_{c_1} + 2 \cdot q_{c_2} + 3 \cdot q_{c_3} + 4 \cdot q_{c_4} + 5 \cdot q_{c_5}
  \label{eq:weighted_sum}
\end{equation}
where $q_{c\_1}$ denotes the number of items rated as no effect, $q_{c\_2}$ denotes the number of items rated as mild, $q_{c\_3}$ denotes the number of items rated as moderate, $q_{c\_4}$ denotes the number of items rated as severe, $q_{c\_5}$ denotes the number of items rated as extremely severe. Then, we save the scores in ascending order of a dataset $Q=\{q_1,q_2,...,q_U\}$, where U is the total number of subjects.

(b)	Calculate the quartile parameter $p_{m\_i}$ to determine the boundary ratios between different stress levels, as shown in Eq. (24).
\begin{equation}
  p_{m_i} = \frac{1}{m} + (m_i - 1) \cdot \frac{1}{m},
  \quad m_i = 1, 2, \dots, m-1
  \label{eq:pi_mi}
\end{equation}
where $m$ is the number of classes, $p_{m\_i}$ represents the relative position of a quantile within the overall score distribution.

(c) Substitute the value of $p_{m\_i}$ into Eq. (25) to calculate the corresponding threshold $\hat{Q}$, which represents the boundary value for each class.
\begin{equation}
  \hat{Q}\big(p_{m_i}\big) = q_k + \big(U \times p_{m_i} - k \big) \, (q_{k+1} - q_k)
  \label{eq:linear_interp}
\end{equation}
where $k = \lfloor U \times p \rfloor$, $q_k$  represents the score of the $k^{th}$ subject and $q_{k+1}$ represents the score of the $(k+1)^{th}$ subject.

(d) Assign labels $Y$ to the subjects based on the calculated thresholds $\hat{Q}$, as shown in Eq. (26).
\begin{equation}
  Y =
  \begin{cases}
    \text{level 1}, & 0 \le Q < \hat{Q}(p_1)            \\[2mm]
    \text{level 2}, & \hat{Q}(p_1) \le Q < \hat{Q}(p_2) \\[1mm]
    \text{level 3}, & \hat{Q}(p_2) \le Q < \hat{Q}(p_3) \\[1mm]
    \text{level 4}, & Q \ge \hat{Q}(p_3)
  \end{cases}
  \label{eq:piecewise_Y}
\end{equation}

Through the mechanism, we obtain objective and balanced data labels $Y$, which are then used for WRFE module training. The training process is optimized using the cross-entropy loss function, as shown in Eq. (27), where $Y_i$ is the converted SD level label for the i-th sample.
\begin{equation}
  L_{\mathrm{WRFE}} = - \sum_{i=1}^{M} Y_i \, \log(P_i)
  \label{eq:wrfe_loss}
\end{equation}
The overall loss $L_{ReTa}$ of ReTBiLa framework combines $L_{BDCD}$ and $L_{WRFE}$, defined as:
\begin{equation}
  L_{\mathrm{ReTa}} = \lambda_1 L_{\mathrm{BDCD}} + (1 - \lambda_1) L_{\mathrm{WRFE}}
  \label{eq:reta_loss}
\end{equation}
where $\lambda_1=0.5$ is a hyperparameter used to balance the contribution of the BDCD module and the WRFE module. The training pseudo-code of our ReTBiLa is illustrated in Algorithm~\ref{alg:retbila_training}. The trained ReTBiLa model is then implemented for inference upon receiving new rs-EEG signals $X_{test}$, and the process is shown in Algorithm~\ref{alg:retbila_inference}. Equation numbers in the pseudocode refer to the equations in this paper.

\begin{algorithm}[t]
  \caption{Training Stage of ReTBiLa}
  \label{alg:retbila_training}
  \begin{algorithmic}[1]
    \STATE \textbf{Input:} ts-EEG $X_{\mathrm{task}}$, rs-EEG $X_{\mathrm{rest}}$, labels $Y$, number of epochs $E$, batch size $B$, number of EEG samples $M$
    \STATE \textbf{Output:} Predicted labels $P$
    \FOR{epoch = 1 to $E$}
    \FOR{iteration = 1 to $M/B$}
    \STATE Add Gaussian noise to $X_{\mathrm{task}}$ by Markov chain with Eq.~(1)
    \STATE Obtain features with Task-Resting Encoder by Eq.~(2)--(8)
    \STATE Decouple latent task-relevant features from rs-EEG with bidirectional decoupling attention decoder by Eq.~(9)--(13)
    \STATE Capture temporal and spatial features with Eq.~(17)--(22)
    \STATE Use Softmax layer to get predicted value $P$
    \STATE Compute loss $L_{\mathrm{ReTa}}$ according to Eq.~(28)
    \IF{$L_{\mathrm{ReTa}}$ is converged}
    \STATE \textbf{break}
    \ENDIF
    \STATE Update ReTBiLa parameters using $\nabla L_{\mathrm{ReTa}}$
    \ENDFOR
    \ENDFOR
  \end{algorithmic}
\end{algorithm}

\begin{algorithm}[t]
  \caption{Inference Stage of ReTBiLa}
  \label{alg:retbila_inference}
  \begin{algorithmic}[1]
    \STATE \textbf{Input:} rs-EEG data $X_{\mathrm{test}}$, initial Gaussian noise, number of EEG samples $M_{\mathrm{test}}$, batch size $B$
    \STATE \textbf{Output:} Predicted labels $P_{\mathrm{test}}$
    \FOR{iteration = 1 to $M_{\mathrm{test}}/B$}
    \STATE Obtain features with Task-Resting Encoder from the Gaussian noise and $X_{\mathrm{test}}$ by Eq.~(2)--(8)
    \STATE Decouple latent task-relevant features from rs-EEG with bidirectional decoupling attention decoder by Eq.~(9)--(13)
    \STATE Capture temporal and spatial features by Eq.~(17)--(22)
    \STATE Get the predicted labels $P_{\mathrm{test}}$
    \ENDFOR
  \end{algorithmic}
\end{algorithm}

4) {\tt{Model evaluation.}} In terms of performance evaluation, we realize that the slice-level accuracy ($Acc$) which evaluates each slice independently, may fail to fully capture subject-level decision-making in practical scenarios for cross subject purpose \cite{ref25}. This is because the slices of EEG signals for each subject are inherently correlated and share common subject-specific characteristics. However, slice-level evaluation treats these slices as independent samples, thereby ignoring and potentially disrupting the intrinsic relationships among slices from the same subject. Therefore, we introduce subject-level accuracy $Acc_{subject}$, which combines multiple $Acc$ from the same subject using majority voting (Eq. (29)), to assess model performance, as formulated in Eq. (30). Here $P_{test}$ denotes the predicted stress level of the subject and $Y$ represents the ground truth label as seen in Eq. (26).
\begin{equation}
  P_{\mathrm{test}} = \arg\max \frac{1}{L/l}
  \sum_{\mathrm{sample\_num}=1}^{L/l}
  \mathbf{1}\big(P_{\mathrm{test}, \mathrm{sample\_num}} = Y \big)
  \label{eq:subject_level_prediction}
\end{equation}
\begin{equation}
  Acc_{\mathrm{subject}} = \frac{\sum_{u_i=1}^{U} \mathbf{1}(P_{\mathrm{test}} = Y)}{U}
  \label{eq:subject_accuracy}
\end{equation}
\section{Experimental  Results}
In this section, we compare our method with SOTA methods and demonstrate its effectiveness through ablation studies and visualization experiments using four datasets (two private datasets and two publicly available datasets \cite{ref26,ref27}). A cross-subject design was used for all experiments, with the aim of efficiently assessing the generalization ability of the proposed model.
\subsection{Datasets}
Four datasets are employed to evaluate the performance of ReTBiLa for metal stress level detection, where both MIST-CNU and MIST-UTP are private datasets, and both Rest-Task dataset \cite{ref26} and Modma dataset \cite{ref27} are publicly available EEG dataset. All participants provided written informed consent prior to the experiments.

\textbf{MIST-CNU} and \textbf{MIST-UTP} were designed based on the MIST paradigm \cite{ref28}, consisting of resting-state phase and task-state phase. The task-state phase included stress and control sessions, each of which involved one four-level (levels 1–4) mental arithmetic task with a duration of 20 min (4 levels × 5 min/level). The reason we adopted MIST paradigm is that, although it primarily induces acute stress, its effects are highly consistent with chronic stress. This is mainly because brain network responses are stable \cite{ref29}, and previous studies have shown that neural responses elicited by acute stress tasks (such as MIST) can predict a subject’s tolerance or susceptibility to chronic stress \cite{ref30}. Since chronic stress is a key risk factor for SD, MIST paradigm allows us to capture neural responses that are indicative of SD risk. Accordingly, we used two EEG datasets derived from the MIST paradigm. MIST-CNU comprises EEG signals using 64 electrodes from 31 subjects (5 males and 26 females) with a sampling rate of 500 Hz, and the MIST-UTP includes 31 subjects (9 males and 22 females) recorded at 500 Hz using 20 electrodes. The dataset was partitioned at the subject level with an 8:2 ratio. Five-fold cross-validation was performed within the training set to select the model configuration with the best performance on the validation set. The final model was retrained on the complete training set and evaluated on the independent test set. To ensure label balanced for the quality of training, the label conversion mechanism introduced in section III.C (3) is used. In this case, we have $U=31$ subjects participating in an $m=4$ classification task. To obtain $p_1$, we use Eq. (24) to calculate $p_1 = \frac{1}{m} = \frac{1}{4} = 0.25$. Then, we can obtain $k = \lfloor U \times p_1 \rfloor = \lfloor 31 \times 0.25 \rfloor = 7$ and $q_{k+1}=25$ denote the scale scores of the $7^{th}$ and $8^{th}$ subject, respectively. Based on Eq. (25), we can obtain the threshold as follows:
\[
  \hat{Q}(0.25) = 23 + (31 \times 0.25 - 7)(25 - 23) = 23.5
\]

Finally, we can obtain the labels of subjects with level 1 using Eq. (26) as shown below:
\[
  Y = \text{level 1}, \quad 0 \le Q < 23.5
\]

According to label conversion mechanism, subjects are divided into four stress levels. The stress levels are used as the labels for rs-EEG signals, as shown in Table II. In the table, there are 14 subjects in the high-stress condition (level 3 and level 4), a number that is close to the 12 subjects scoring above the norm on the Adolescent Life Events Scale. This indicates that the adopted label conversion mechanism aligns well with the Adolescent Life Events Scale and exhibits good discriminative capability.
\begin{table}[htbp]
  \caption{Distribution of Subjects Across Stress Levels Determined by Quartile Thresholding}
  \label{tab:stress_distribution}
  \centering
  \renewcommand{\arraystretch}{1.2}
  \begin{tabular}{lcc}
    \hline
    \textbf{Stress Level} & \textbf{Range of Score} & \textbf{Number of Subjects} \\
    \hline
    Level 1 (L1)          & 0--23.5                 & 9                           \\
    Level 2 (L2)          & 23.5--28.5              & 8                           \\
    Level 3 (L3)          & 28.5--43.5              & 7                           \\
    Level 4 (L4)          & $>43.5$                 & 7                           \\
    \hline
  \end{tabular}
\end{table}

\textbf{Public Rest-Task dataset\textsuperscript{1}} utilized in this study is a EEG dataset across multiple subject-driven states. It includes recordings from resting states and subtraction tasks using 61 electrodes, where 21 subjects (4 males and 17 females) were employed with a sampling rate of 500 Hz.

\textbf{Public Modma dataset\textsuperscript{2}} is an EEG dataset designed for depression research, including both rs-EEG and task state EEG recordings, where 30 subjects (15 patients with major depressive disorder and 15 healthy controls) were employed with a sampling rate of 250 Hz.
\begin{table}[h]
  \caption{Computational Complexity Comparison}
  \label{tab:complexity_comparison}
  \centering
  \renewcommand{\arraystretch}{1.2}
  \begin{tabular}{lccc}
    \hline
    \textbf{Network}                                                            & \textbf{Params} &
    \begin{tabular}[c]{@{}c@{}}\textbf{Model Size}\\ \textbf{(MB)}\end{tabular} &
    \begin{tabular}[c]{@{}c@{}}\textbf{Inference Time}\\ \textbf{per Sample (ms)}\end{tabular}                    \\
    \hline
    Diffusion-TS                                                                & 294{,}390       & 1.12   & 750  \\
    BDCD module                                                                 & 2{,}135{,}030   & 8.14   & 990  \\
    \hline
    EEGNet                                                                      & 672             & 0.0026 & 0.11 \\
    WRFE module                                                                 & 29{,}824{,}241  & 113.77 & 0.89 \\
    \hline
  \end{tabular}
\end{table}

\textbf{System Environment and Parameter Configuration.} ReTBiLa is implemented in a Python environment using Pytorch-cuda 12.1 backend on a NVIDIA GeForce RTX4090. Adam is adopted to optimize the network. The initial learning rate is set to 1e-6. To assess the practicality and efficiency of BDCD module and WRFE module, we formally analyze the parameter count (Params), model size (in MB), and inference time per sample (in milliseconds) for each module, with detailed statistics shown in Table $ \mathrm{III} $. It is seen that Diffusion-TS contains 294390 parameters, corresponding to a model size of 1.12 MB, and requires 750 ms for single-sample inference. The BDCD module significantly increases model complexity, with 2135030 parameters, a model size of 8.14 MB, and an inference time of 990 ms per sample. The increase in parameter count arises from the introduction of the bidirectional decoupling module. The EEGNet is extremely lightweight, consisting of only 672 parameters, a negligible model size of 0.0026 MB, and a fast inference time of 0.11 ms. While the proposed WRFE module introduces a substantially larger number of parameters (29,824,241) and a corresponding model size of 113.77 MB compared with the baseline EEGNet, it achieves a single-sample inference time of only 0.89 ms. These results suggest that the increased model capacity enables WRFE to better capture complex spatiotemporal dynamics while maintaining inference latency within the range required for real-time clinical SD screening, demonstrating its practical deployment feasibility.

\textbf{Evaluation Metrics.} In this study, the quality of the generated EEG signals is evaluated using Sliced Wasserstein Distance (SWD) and Context-FID, which assess signal fidelity from complementary perspectives. Specifically, SWD emphasizes local distribution characteristics, evaluating the consistency of low-level features such as waveform morphology, temporal dynamics, and spectral structures. It reflects the extent to which the generated signals preserve fine-grained neural activity patterns. In contrast, Context-FID focuses on global semantic representations. By comparing feature distributions extracted from a pretrained network, it measures the distance in the neural representation space, assessing whether the generated signals preserve high-level brain functional characteristics (e.g., cognitive or task states) and spatial dependencies among EEG channels. The combination of SWD (low-level temporal/spectral fidelity) and Context-FID (high-level semantic consistency) enables a comprehensive evaluation, reducing the limitations of relying on a single metric. For the downstream classification task, we adopt the following metrics: slice-level accuracy (Acc) and subject-level accuracy ($Acc_{subject}$) , which reflect overall and subject-level correctness, respectively; precision (Pre) and recall (Rec), which measure the correctness of positive identifications and the coverage of actual positives; the F1 score, representing the harmonic mean of precision and recall; and the Area Under the Curve (AUC), which evaluates the model’s discriminative ability across all decision thresholds.
\subsection{Comparison with SOTA}
Given the novelty of our proposed ReTBiLa, a direct comparison with end-to-end counterparts is not feasible. Consequently, we validate our design by evaluating its two core modules—the BDCD and WRFE—separately against relevant state-of-the-art methods.

1) {\tt{Evaluation on the BDCD Module.}} To assess the generalizability and effectiveness of the BDCD module in generating high-fidelity ts-EEG from rs-EEG signals, we compare it against three prominent generative frameworks: C-WGAN \cite{ref31}, TimeGAN \cite{ref32}, and Diffusion-TS \cite{ref19}. TimeGAN introduces a temporal embedding mechanism to preserve the sequential consistency in time-series generation. However, this model lacks task-specific conditional constraints during the generation process. In contrast, C-WGAN, as a conditional adversarial framework, can generate data under specific class constraints. Meanwhile, Diffusion-TS achieves higher training stability and greater sample diversity through the diffusion process. The proposed BDCD module extends Diffusion-TS by introducing rs-EEG as a conditional prior knowledge and incorporating a bidirectional decoupling attention mechanism, enabling more accurate task-rest correspondence learning. The quantitative results, evaluated using SWD and Context-FID (lower is better), are presented in Table $ \mathrm{IV} $.
\begin{table}[htbp]
  \centering
  \caption{Comparison between the BDCD module and SOTAs}
  \label{tab:bdcd_comparison}
  \begin{tabular}{lcc}
    \hline
    \textbf{Method}                       & \textbf{SWD}                                   & \textbf{Context-FID}         \\
    \hline
    \textbf{Dataset}                      & \multicolumn{2}{c}{\textit{MIST-CNU dataset}}                                 \\
    \hline
    C-WGAN                                & 0.0961 $\pm$ 0.0269                            & 11.7481 $\pm$ 0.5893         \\
    TimeGAN                               & 0.0979 $\pm$ 0.0165                            & 17.0576 $\pm$ 3.5632         \\
    Diffusion-TS                          & 0.1188 $\pm$ 0.0175                            & 1.3249 $\pm$ 0.3534          \\
    \textbf{BDCD module}                  & \textbf{0.0828 $\pm$ 0.0254}                   & \textbf{0.8232 $\pm$ 0.1961} \\
    \hline
    \textbf{Dataset}                      & \multicolumn{2}{c}{\textit{MIST-UTP dataset}}                                 \\
    \hline
    C-WGAN                                & 0.1216 $\pm$ 0.0113                            & 43.4855 $\pm$ 2.8523         \\
    TimeGAN                               & 0.1187 $\pm$ 0.0124                            & 17.8890 $\pm$ 2.9578         \\
    Diffusion-TS                          &
    0.0677 $\pm$ 0.0001                   & 13.7015 $\pm$ 0.9915                                                          \\
    \textbf{BDCD module}                  &
    \textbf{0.0454} $\pm$ \textbf{0.0012} &
    \textbf{11.4492} $\pm$ \textbf{2.6204}                                                                                \\
    \hline
    \textbf{Dataset}                      & \multicolumn{2}{c}{\textit{Rest-Task dataset}}                                \\
    \hline
    C-WGAN                                & 0.1323 $\pm$ 0.0341                            & 25.3738 $\pm$ 2.3581         \\
    TimeGAN                               & 0.0977 $\pm$ 0.0498                            & 10.5505 $\pm$ 1.0178         \\
    Diffusion-TS                          &
    0.1355 $\pm$ 0.0002                   & 8.0249 $\pm$ 1.0740                                                           \\
    \textbf{BDCD module}                  &
    \textbf{0.0725} $\pm$ \textbf{0.0001} &
    \textbf{6.7882} $\pm$ \textbf{0.1110}                                                                                 \\
    \hline
    \textbf{Dataset}                      & \multicolumn{2}{c}{\textit{Modma dataset}}                                    \\
    \hline
    C-WGAN                                & 0.4930 $\pm$ 0.0120                            & 9.0016 $\pm$ 0.7426          \\
    TimeGAN                               & 0.4450 $\pm$ 0.0016                            & 3.5370 $\pm$ 0.6719          \\
    Diffusion-TS                          & 0.0718 $\pm$ 0.0015                            & 4.4522 $\pm$ 3.1369          \\
    \textbf{BDCD module}                  &
    \textbf{0.0438} $\pm$ \textbf{0.0027} & \textbf{3.4519 $\pm$ 0.6148}                                                  \\
    \hline
  \end{tabular}
\end{table}

The exceptional performance of our BDCD module, as detailed in Table $ \mathrm{IV} $, is directly attributable to its novel bidirectional decoupling attention mechanism. This mechanism empowers the module to extract precise, latent task-related features from rs-EEG by decoupling ts-EEG to provide explicit guidance, significantly enhancing the quality of the synthesized signals. Specifically, the BDCD substantially surpasses C-WGAN in Context-FID, achieving remarkable reductions of 10.92 (92.99\%), 30.24 (69.57\%), 17.61 (69.39\%) and 5.54 (61.65\%) on the MIST-CNU, MIST-UTP, Rest-Task and Modma datasets, respectively. The BDCD also achieves a lower SWD (0.0768) compared to TimeGAN (0.0977) on the Rest-Task dataset. This improvement stems from our fundamental shift away from direct noise-to-signal generation. Instead, BDCD employs a progressive denoising approach that, through multiple iterative steps, meticulously restores fine-grained EEG variations and captures temporal dynamics. This process not only enhances signal fidelity but also mitigates common GAN failures like training instability and mode collapse, resulting in superior temporal coherence. Crucially, the BDCD even surpasses its direct backbone, Diffusion-TS. Our module consistently achieves lower Context-FID scores, with reductions of 0.5 (37.86\%) on MIST-CNU, 0.46 (3.38\%) on MIST-UTP, a 3.27\% reduction on Rest-Task and a 22.46\% reduction on Modma dataset. These superior results, across both SWD and Context-FID metrics, can be collectively attributed to the proposed bidirectional decoupling attention decoder. This mechanism is the key innovation that leverages task-state information to effectively guide the progressive denoising process, enabling the generation of contextually rich and temporally precise EEG signals.

2) {\tt{Evaluation on the WRFE Module.}} To validate the WRFE module, we benchmark its classification performance against several SOTA methods including EEGNet \cite{ref33}, LaBraM \cite{ref34}, MuLHiTA \cite{ref35}, BIOT \cite{ref36} and EEG-ConvMamba \cite{ref37}. EEGNet is a compact convolutional framework designed to capture the spatial characteristics of EEG signals. However, it lacks the ability to model temporal dependencies. MuLHiTA employs a hierarchical temporal attention mechanism to extract both intra- and inter-slice temporal dependencies.  In contrast, BIOT divides EEG data into fixed-length tokens and applies a Transformer architecture to jointly learn spatial-temporal representations. Similarly, LaBraM introduces a masking strategy to enhance the learning of both temporal and spatial features. The results, summarized in Table $\mathrm{V}$, demonstrate that our WRFE module substantially outperforms all competing methods across all metrics on the MIST-CNU dataset and Modma dataset. The superiority of WRFE is first highlighted when compared to models with limited feature extraction capabilities. For instance, WRFE achieves an accuracy of 52.29\%, a significant 16.72\% improvement over EEGNet (p $<$ 0.05) on MIST-CNU dataset, which captures only spatial features. But EEGNet exhibits a strong class prediction bias, which inflates Recall while degrading overall classification accuracy. Similarly, WRFE outperforms MuLHiTA (32.62\% Acc on the MIST-CNU dataset and 67.68\% Acc on Modma dataset), which focuses primarily on temporal dependencies. This substantial gap validates our core design choice: a holistic feature extraction strategy that effectively integrates both spatial and temporal information.
\begin{table}[htbp]
  \centering
  \scriptsize 
  \setlength{\tabcolsep}{1.1pt} 
  \caption{Comparison between WRFE module and SOTAs}
  \label{tab:wrfe_comparison}
  \begin{tabular}{l*{5}{>{\centering\arraybackslash}p{1.5cm}}}
    \hline
    \textbf{Method}  & \textbf{ACC (\%)}                             & \textbf{Pre (\%)}        & \textbf{Rec (\%)}        & \textbf{F1 (\%)}         & \textbf{AUC (\%)}       \\
    \hline
    \textbf{Dataset} & \multicolumn{5}{c}{\textit{MIST-CNU Dataset}}                                                                                                            \\
    \hline
    EEGNet*          & 35.57$\pm$3.96                                & 35.58$\pm$3.78           & 35.57$\pm$3.95           & 29.36$\pm$2.54           & 56.23$\pm$3.97          \\
    MuLHiTA*         & 32.62$\pm$1.04                                & 29.75$\pm$0.23           & 32.63$\pm$1.04           & 28.77$\pm$0.23           & 47.10$\pm$1.19          \\
    BIOT*            & 26.31$\pm$0.47                                & 34.45$\pm$0.01           & 35.08$\pm$0.01           & 22.46$\pm$0.04           & 57.24$\pm$0.01          \\
    LaBraM*          & 34.70$\pm$0.10                                & 35.50$\pm$1.77           & 34.56$\pm$0.78           & 17.80$\pm$0.23           & 42.46$\pm$1.47          \\
    \makecell[l]{EEG-Conv                                                                                                                                                       \\Mamba*} & 35.60$\pm$8.91 & 30.19$\pm$8.67 & 35.60$\pm$8.91 & 30.48$\pm$9.59 & 58.62$\pm$7.37 \\
    \textbf{WRFE}    & \textbf{52.29$\pm$3.13}                       & \textbf{59.92$\pm$2.96}  & \textbf{52.29$\pm$3.13}  & \textbf{49.28$\pm$4.35}  & \textbf{79.97$\pm$2.62} \\
    \hline
    \textbf{Dataset} & \multicolumn{5}{c}{\textit{Modma Dataset}}                                                                                                               \\
    \hline
    EEGNet*          & 50.04$\pm$10.01                               & 50.12$\pm$6.02           & 84.80$\pm$9.18           & 62.97$\pm$6.92           & 36.82$\pm$21.41         \\
    MuLHiTA          & 67.68$\pm$17.44                               & 69.74$\pm$18.52          & 61.83$\pm$25.03          & 65.16$\pm$22.47          & 72.53$\pm$22.13         \\
    BIOT*            & 57.48$\pm$18.58                               & 61.22$\pm$20.64          & 57.48$\pm$18.58          & 57.34$\pm$19.55          & 58.96$\pm$28.72         \\
    LaBraM*          & 55.92$\pm$9.68                                & 60.98$\pm$20.62          & 51.92$\pm$26.78          & 52.16$\pm$17.04          & 52.53$\pm$6.20          \\
    \makecell[l]{EEG-Conv                                                                                                                                                       \\Mamba*} & 78.52$\pm$18.20 & 79.87$\pm$18.20 & 78.52$\pm$18.20 & 78.22$\pm$18.34 & 81.91$\pm$18.59 \\
    \textbf{WRFE}    & \textbf{84.88$\pm$19.03}                      & \textbf{89.49$\pm$10.21} & \textbf{84.88$\pm$19.03} & \textbf{83.26$\pm$22.79} & \textbf{98.57$\pm$8.60} \\
    \hline
  \end{tabular}

  \vspace{2mm}
  \footnotesize \raggedright
  p-value indicates the significant difference of ACC between WRFE module and SOTAs (*p $<$ 0.05).
\end{table}
More impressively, our WRFE surpasses more advanced models that also attempt to capture spatio-temporal features. It outperforms LaBraM, BIOT and EEG-ConvMamba by large margins, with accuracy improvements of 17.59\%, 25.98\% and 17.36\%, and F1-score gains of 31.48\%, 26.82\% and 18.8\% on the MIST-CNU dataset, respectively. We attribute this decisive advantage to our novel use of Riemannian geometry for spatial representation. While LaBraM, BIOT and EEG-ConvMamba operate in Euclidean space, which fails to fully preserve the intrinsic spatial structure of EEG signals, our approach maps the covariance matrices of EEG data onto a Symmetric Positive Definite (SPD) manifold. This transformation more faithfully maintains the spatial relationships among electrodes, providing a richer foundation for the subsequent classification task \cite{ref38}.

\subsection{Ablation Study}
1) {\tt{Ablation Study on the BDCD module.}} To validate the contribution of each component within our BDCD module, we conducted a meticulous ablation study on the MIST-CNU, MIST-UTP, Rest-Task dataset and Modma dataset, as detailed in Table $\mathrm{VI}$. The study involves a progressive build-up of the model: (1) Diffusion-TS (the baseline), (2) Diffusion-TS+BDM (baseline with our Bidirectional Decoupling Mechanism), and (3) the full BDCD module (which adds a covariance loss).

Step 1: Impact of the Bidirectional Decoupling Mechanism (BDM). Introducing the BDM into the Diffusion-TS baseline yields immediate and substantial improvements across all datasets. As shown in Table $\mathrm{VI}$, Diffusion-TS+BDM achieves significantly lower SWD scores, with reductions of 18.18\% (MIST-CNU), 14.77\% (MIST-UTP), a remarkable 44.28\% (Rest-Task) and 38.99\% (Modma). This confirms that using ts-EEG to guide the synthesis process is highly effective. Furthermore, the Context-FID score on MIST-UTP drops by 16.05\%, demonstrating that the BDM enables the model to extract more contextually relevant features from rs-EEG.

Step 2: Impact of the Covariance Loss. Building on the BDM-enhanced model, we then incorporated the covariance loss to form the complete BDCD module. This final addition leads to further performance gains, with Context-FID scores improving by an additional 26.54\% (MIST-CNU), 5.68\% (MIST-UTP), 11.45\% (Rest-Task) and 22.46\% (Modma). This consistent enhancement validates the covariance loss as a crucial component for optimizing the training process and refining the generated signals. In summary, the ablation study systematically confirms the effectiveness of each proposed component. The BDM provides essential guidance from task-state data, while the covariance loss further refines the optimization. Their synergistic combination in the BDCD module achieves the best performance across all metrics, demonstrating a well-founded and robust design.
\begin{figure*}[t]
  \centering
  \includegraphics[width=0.8\textwidth]{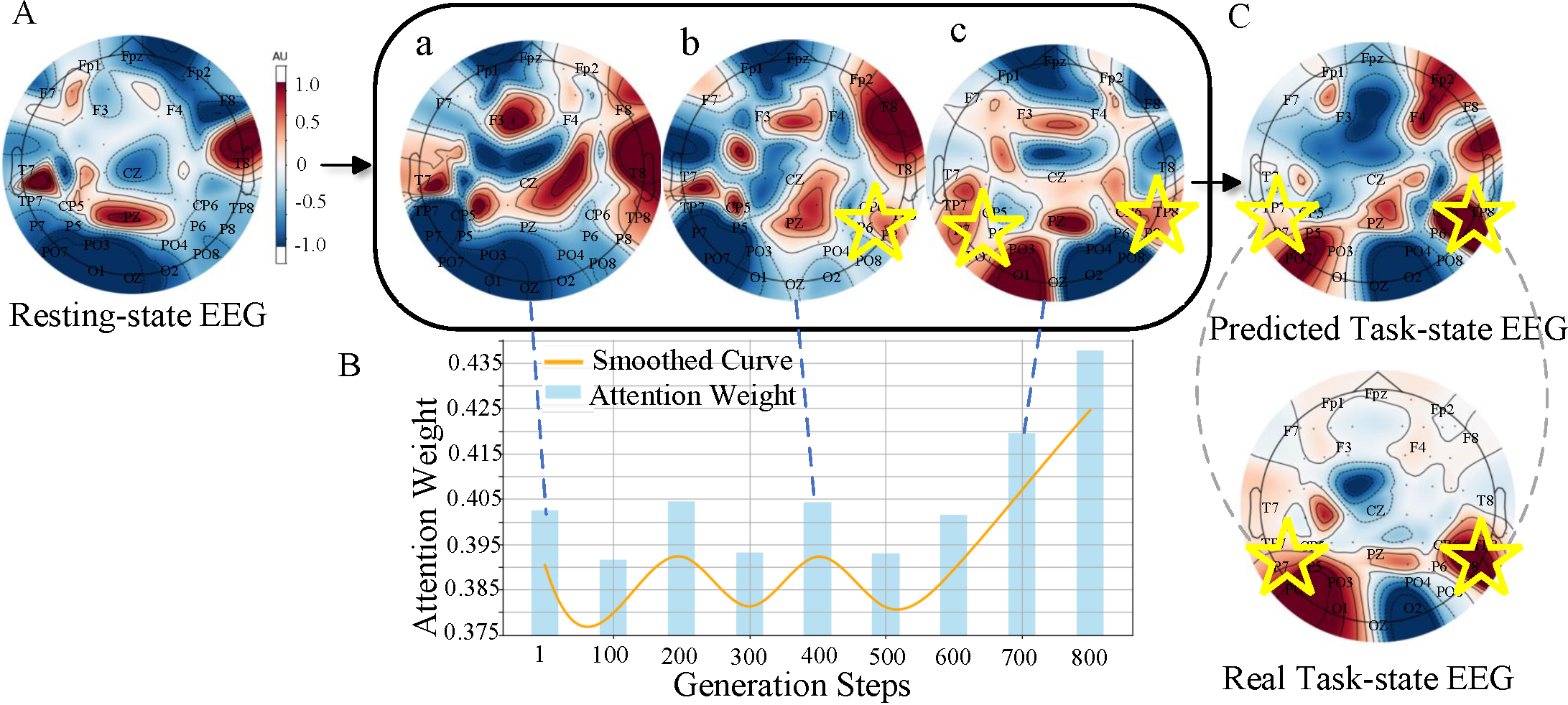}
  \caption{Visualization of latent feature extraction process by the BDCD module. A. The panel illustrates a step-by-step process by which BDCD gradually mines task-related latent features from rs-EEG signals and generates ts-EEG signals. a, b, c show the EEG topographic maps while extracting ts-EEG features at Generation Step = 1, 400, 700. \ding{73} mark the key features in process. B. Panel shows the changes in cross-attention weights at each time step during the generation process revealing how attention of module shifts throughout the feature extraction process.}
  \label{figure2}
\end{figure*}

\begin{table}[htbp]
  \centering
  \caption{The results for ablation study on MIST-CNU dataset, MIST-UTP dataset and Rest-Task dataset}
  \label{tab:ablation_comparison}
  \begin{tabular}{lcc}
    \hline
    \textbf{Method}      & \textbf{SWD}                                   & \textbf{Context-FID}          \\
    \hline
    \textbf{Dataset}     & \multicolumn{2}{c}{\textit{MIST-CNU dataset}}                                  \\
    \hline
    Diffusion-TS         & 0.1188 $\pm$ 0.0175                            & 1.3249 $\pm$ 0.3534           \\
    Diffusion-TS+BDM     & 0.0918 $\pm$ 0.0201                            & 1.1303 $\pm$ 0.1360           \\
    \textbf{BDCD module} & \textbf{0.0828 $\pm$ 0.0254}                   & \textbf{0.8232 $\pm$ 0.1961}  \\
    \hline
    \textbf{Dataset}     & \multicolumn{2}{c}{\textit{MIST-UTP dataset}}                                  \\
    \hline
    Diffusion-TS         & 0.0677 $\pm$ 0.0001                            & 13.7015 $\pm$ 0.9915          \\
    Diffusion-TS+BDM     & 0.0577 $\pm$ 0.0284                            & 12.1325 $\pm$ 0.0078          \\
    \textbf{BDCD module} & \textbf{0.0454 $\pm$ 0.0012}                   & \textbf{11.4492 $\pm$ 2.6204} \\
    \hline
    \textbf{Dataset}     & \multicolumn{2}{c}{\textit{Rest-Task dataset}}                                 \\
    \hline
    Diffusion-TS         & 0.1355 $\pm$ 0.0002                            & 8.0249 $\pm$ 1.0740           \\
    Diffusion-TS+BDM     & 0.0952 $\pm$ 0.0012                            & 7.8628 $\pm$ 1.8625           \\
    \textbf{BDCD module} & \textbf{0.0725 $\pm$ 0.0001}                   & \textbf{6.7882 $\pm$ 0.1110}  \\
    \hline
    \textbf{Dataset}     & \multicolumn{2}{c}{\textit{MODMA dataset}}                                     \\
    \hline
    Diffusion-TS         & 0.0718 $\pm$ 0.0015                            & 4.4522 $\pm$ 3.1369           \\
    Diffusion-TS+BDM     & 0.0690 $\pm$ 0.0055                            & 4.3253 $\pm$ 2.1886           \\
    \textbf{BDCD module} & \textbf{0.0438 $\pm$ 0.0027}                   & \textbf{3.4519 $\pm$ 0.6148}  \\
    \hline
  \end{tabular}
\end{table}

2) {\tt{Ablation Study on the WRFE module.}}  To validate the contribution of each component within the WRFE module, we conducted a systematic ablation study on our private MIST-CNU dataset and the public Modma dataset. The study progressively builds upon the EEGNet baseline: (1) EEGNet, (2) EEGNet+WCov (adding Wavelet Convolution for temporal features), (3) EEGNet+RM (adding Riemannian Manifold for spatial features), and (4) the full WRFE module (integrating both), as detailed in Table $\mathrm{VII}$.

\begin{table}[htbp]
  \centering
  \scriptsize 
  \setlength{\tabcolsep}{0.01pt} 
  \caption{The results for ablation study on MIST-CNU dataset and Modma dataset}
  \label{tab:wrfe_ablation}
  \begin{tabular}{l*{5}{>{\centering\arraybackslash}p{1.5cm}}}
    \hline
    \textbf{Method}  & \textbf{ACC (\%)}                             & \textbf{Pre (\%)}        & \textbf{Rec (\%)}        & \textbf{F1 (\%)}         & \textbf{AUC (\%)}       \\
    \hline
    \textbf{Dataset} & \multicolumn{5}{c}{\textit{MIST-CNU Dataset}}                                                                                                            \\
    \hline
    EEGNet*          & 35.57$\pm$3.96                                & 35.58$\pm$3.78           & 35.57$\pm$3.95           & 29.36$\pm$2.54           & 56.23$\pm$3.97          \\
    EEGNet+RM*       & 40.21$\pm$2.78                                & 45.23$\pm$2.71           & 40.22$\pm$2.79           & 36.68$\pm$0.46           & 66.83$\pm$0.22          \\
    EEGNet+WCov*     & 37.50$\pm$1.71                                & 42.91$\pm$3.12           & 37.50$\pm$1.71           & 31.03$\pm$0.38           & 62.84$\pm$2.45          \\
    \textbf{WRFE}    & \textbf{52.29$\pm$3.13}                       & \textbf{59.92$\pm$2.96}  & \textbf{52.29$\pm$3.13}  & \textbf{49.28$\pm$4.35}  & \textbf{79.97$\pm$2.62} \\
    \hline
    \textbf{Dataset} & \multicolumn{5}{c}{\textit{Modma Dataset}}                                                                                                               \\
    \hline
    EEGNet*          & 50.04$\pm$10.01                               & 50.12$\pm$6.02           & 84.80$\pm$9.18           & 62.97$\pm$6.92           & 36.82$\pm$21.41         \\
    EEGNet+RM        & 77.80$\pm$7.81                                & 82.17$\pm$5.98           & 77.80$\pm$7.81           & 76.88$\pm$8.62           & 91.91$\pm$5.94          \\
    EEGNet+WCov      & 83.76$\pm$18.41                               & 88.02$\pm$12.32          & 83.76$\pm$18.42          & 82.52$\pm$20.57          & 97.07$\pm$5.47          \\
    \textbf{WRFE}    & \textbf{84.88$\pm$19.03}                      & \textbf{89.49$\pm$10.21} & \textbf{84.88$\pm$19.03} & \textbf{83.26$\pm$22.79} & \textbf{98.57$\pm$8.60} \\
    \hline
  \end{tabular}

  \vspace{2mm}
  \footnotesize \raggedright
  p-value indicates the significant difference of ACC between WRFE module and other networks (*p $<$ 0.05).
\end{table}

Step 1: Impact of Temporal Feature Extraction. Incorporating wavelet convolution (EEGNet+WCov) immediately improves upon the baseline. As shown in Table $\mathrm{VII}$, this variant achieves a 34.84\% higher accuracy and a 39.37\% higher precision on the Modma dataset. The gains in F1-score (+1.67\%) and AUC (+6.61\%) further indicate that this temporal enhancement improves the model’s stability and generalization ability on the MIST-CNU dataset.

Step 2: Impact of Spatial Feature Extraction. We then evaluated the contribution of our spatial feature extractor. The EEGNet+RM model, which leverages the Riemannian manifold, significantly outperforms both the baseline and the temporal-only model, with accuracy improvements of 4.64\% and 2.71\% on the MIST-CNU dataset, respectively. This result strongly validates the advantage of mapping EEG data onto the Riemannian manifold for preserving intrinsic spatial relationships.

Step 3: Synergistic Combination in the WRFE Module. The full WRFE module, which integrates both temporal and spatial feature extraction, achieves the best performance across all metrics. It surpasses the single-feature models by a large margin, with Acc gains of 12.08\% over EEGNet+RM and 14.79\% over EEGNet+WCov on the MST-CNU dataset. On the Modma dataset, the WRFE module achieves accuracy (Acc) improvements of 7.08\% and 1.12\% over EEGNet+RM and EEGNet+WCov, respectively. Superior performance in Pre, Rec, F1, and AUC further confirms that the WRFE module possesses a more powerful and holistic modeling capability. While both EEGNet+RM and EEGNet+WCov achieve better performance than the EEGNet baseline, their relative performance differs between the two datasets. In the MIST-CNU dataset, EEGNet+RM achieves higher accuracy (40.21\%) compared with EEGNet+WCov (37.50\%), since the discrimination of stress levels mainly relies on inter-regional functional-connectivity differences\cite{ref39} captured by EEGNet+RM for brain-network coordination. By contrast, on the Modma dataset, EEGNet+WCov reaches an accuracy of 83.76\%, exceeding the 77.80\% accuracy obtained by EEGNet+RM, as time-frequency oscillatory features\cite{ref40} extracted by EEGNet+WCov act as the primary discriminative biomarkers.

In conclusion, this ablation study systematically proves the effectiveness of each proposed component. More importantly, it demonstrates that their synergistic combination—capturing spatial-temporal features within the Riemannian manifold space—is the key to achieving optimal performance on the SD detection task.
\subsection{Visual Analysis of the BDCD module}
To test our hypothesis that the BDCD module can progressively uncover latent task-related features from rs-EEG, we conducted a visual analysis of the denoising process. Fig 3 presents the EEG topographic maps at various generation steps (Panel A), the corresponding cross-attention weights (Panel B), and the ground-truth ts-EEG (Panel C) for a representative subject ($21^{st}$ subject). The generation process begins at $S = 1$ with a state resembling random noise, where task-related features are absent. This is reflected in the low, uniform attention weights in Panel B. As the denoising progresses to $S = 400$, a crucial transition occurs. Noticeable activations emerge over the right temporoparietal junction (electrodes TP8, P8, P6), a region implicated in stress-related neural responses. This spatial development is mirrored by a significant increase in attention weights (Panel B), indicating that the model is actively focusing on and extracting these nascent task-related features from the rs-EEG. By $S = 700$, the model’s understanding deepens. Activations spread to the left temporoparietal regions (TP7, P7, PO7), which are associated with higher-order cognitive processing under stress. The attention weights continue to rise, confirming the model’s growing confidence in these features. The final generated EEG ($S = 1000$) exhibits a spatial distribution pattern that is highly consistent with the real ts-EEG shown in Panel C. This visual trajectory provides compelling evidence that the BDCD module successfully and incrementally reconstructs the complex neural signatures of a task, starting from a baseline rs-EEG state.
\subsection{Visual Analysis of WRFE Module}
To verify the hypothesis that cognitive processes are associated with emotional states in the proposed experimental paradigm, we conducted a visual analysis of EEG signals from both the temporal and spatial perspectives. As shown in Fig 4, it illustrates the EEG activation patterns under different stress levels using wavelet-based activation heatmaps, where the horizontal axis represents EEG channels and the vertical axis corresponds to the $ \delta $, $ \theta $, $ \alpha $, $ \beta $ and $ \gamma $ frequency bands. Fig 5 presents a permutation-based channel importance analysis, which enables to quantify the contribution of different brain regions to the classification task. In this panel, the horizontal axis denotes EEG channels, while the vertical axis represents the change in classification accuracy $\Delta \mathrm{Acc}$. Specifically, Acc$_{\mathrm{full}}$ denotes the slice-level accuracy Acc of the full model on the samples in the same test set, where all channels are unchanged. For each channel~$c$, we randomly permute its time series while keeping all other channels unchanged, and compute Acc$_{\mathrm{perm}}(c)$. The change is defined as
\begin{equation}
  \Delta \mathrm{Acc}_c = \mathrm{Acc}_{\mathrm{full}} - \mathrm{Acc}_{\mathrm{perm}}(c).
\end{equation}
A positive value indicates that channel~$c$ contributes positively to classification. A larger $\Delta \mathrm{Acc}$ indicates a greater contribution of the corresponding channel to model performance.
\begin{figure}[htbp]  
  \centering
  \includegraphics[width=\columnwidth]{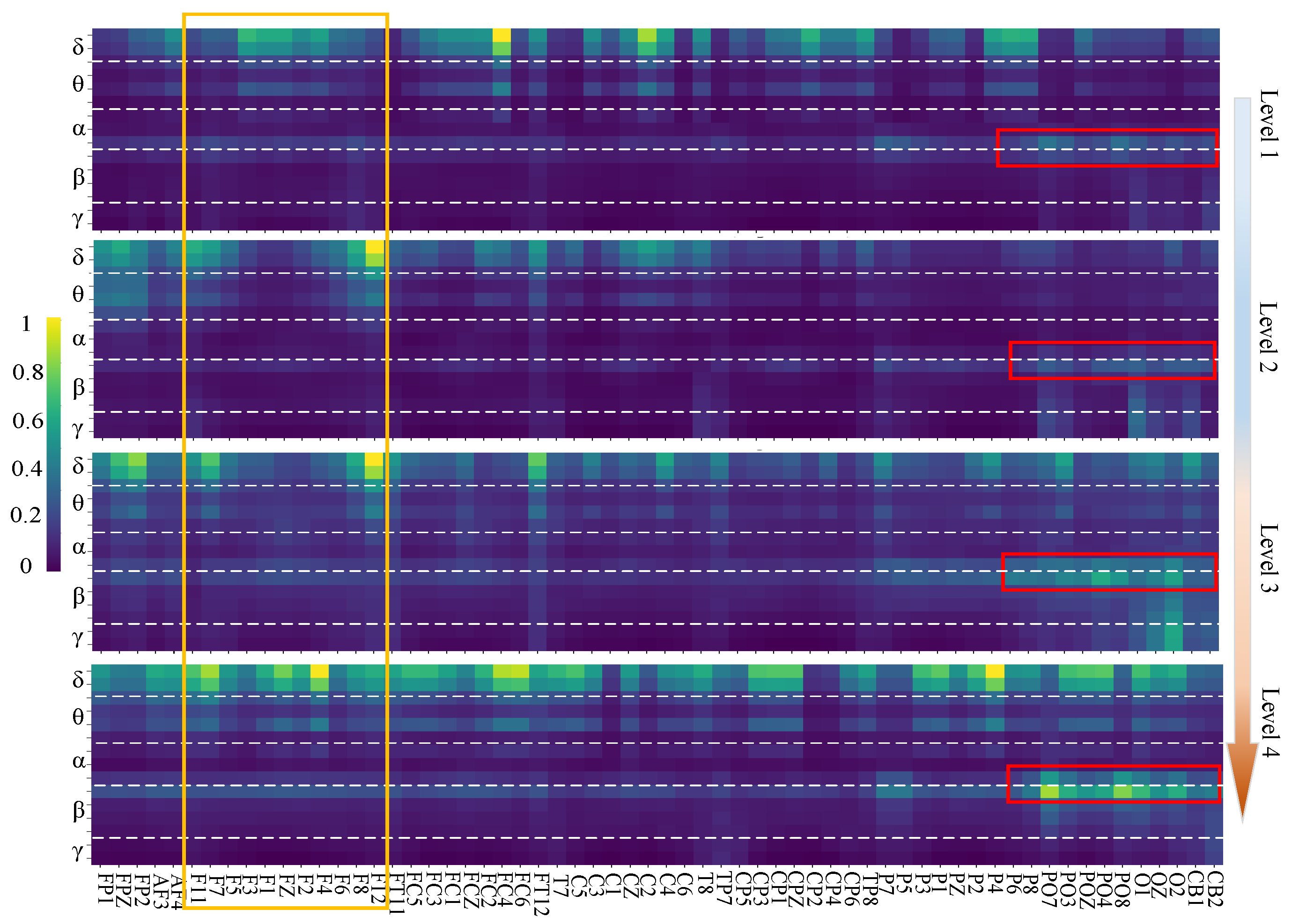}
  \caption{Visualization of temporal features extraction process by the WRFE module. It shows how the wavelet convolution captures frequency feature under different stress levels. The red rectangles highlight the distinct responses of the $ \alpha $ and $\beta$ bands across varying stress conditions, while the yellow rectangles indicate stress-related variations in the $\delta$ band.}
  \label{fig_1}
\end{figure}

From the temporal feature extraction perspective, wavelet convolutions are employed to extract frequency-specific features under different stress levels. As shown in Fig. 4, distinct activation patterns can be observed across stress conditions, where the red rectangles highlight significant changes in the $ \alpha $ and $ \beta $ bands, while the yellow rectangles indicate low-frequency activity in frontal regions. Under low-stress conditions (e.g., Level 1), the activation intensities in  both the $ \alpha $ and $ \beta $ bands remain relatively weak. In contrast, under high-stress conditions (e.g., Level 4), $ \beta $ band activity is markedly enhanced, whereas $ \alpha $ band activity exhibits a noticeable suppression, which forms a clear $ \alpha $-blocking pattern. Meanwhile, as stress levels increase, cognitive load correspondingly rises, which leads to progressively more pronounced $ \delta $ band activity in the frontal regions. These observations suggest that wavelet convolution is capable of capturing stress- and cognition-related spectral modulations across multiple frequency bands. Specifically, the suppression of $ \alpha $ activity accompanied by enhanced $ \beta $ activation reflects heightened cortical activation under stress, while the increased frontal $ \delta $ band activity indicates greater engagement of cognitive control and executive processes as task demands rise. Prior studies have shown that increasing working memory load is typically associated with $ \alpha $-blocking phenomena, particularly in parietal regions \cite{ref41}.
\begin{figure}[htbp]  
  \centering
  \includegraphics[width=\columnwidth]{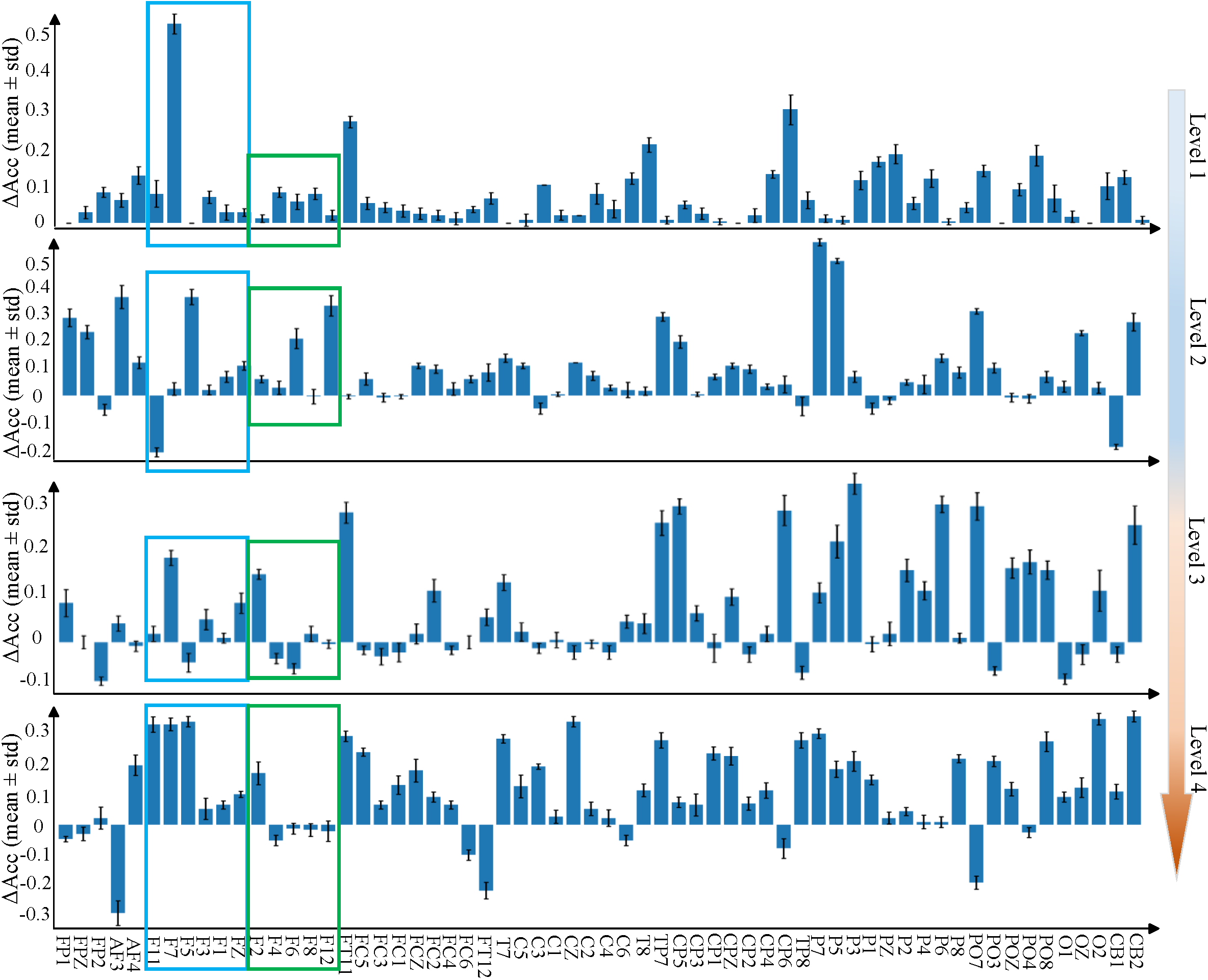}
  \caption{Visualization of spatial features extraction by the WRFE module. Changes in channel importance across different stress levels. The blue regions denote variations in functional connectivity within the left prefrontal cortex under different stress conditions, whereas the green regions represent corresponding functional connectivity changes in the right prefrontal cortex.}
  \label{fig_1}
\end{figure}

From the spatial feature extraction perspective, Fig. 5 reveals clear hemispheric differences in channel importance as cognitive task difficulty increases. Specifically, the blue rectangles indicate that the importance of channels located in the left prefrontal regions (Fz, F1, F3, F5, F7, F11) is significantly enhanced with increasing task difficulty. In contrast, the green rectangles show a noticeable reduction in channel importance in the right prefrontal regions (F2, F4, F6, F8, F12). This asymmetric spatial distribution suggests distinct functional modulations across the two hemispheres. These spatial patterns indicate a redistribution of functional connectivity associated with cognitive–emotional interactions. The increased importance of left prefrontal channels implies strengthened functional connectivity related to executive control and cognitive processing, whereas the reduced importance in right prefrontal regions suggests a relative weakening of connectivity associated with emotional regulation. Existing studies have reported that increases in task difficulty often induce changes in emotional states, leading to asymmetric functional connectivity between the hemispheres: functional connectivity in the left prefrontal cortex, which is closely associated with executive control and cognitive processing, tends to increase, while connectivity in the right prefrontal cortex, more strongly related to emotional regulation, tends to decrease \cite{ref42}. In conclusion, the spatiotemporal visualization results indicate that the proposed model can effectively capture the coupling between cognitive variations and emotion regulation in EEG signals, thereby providing strong support for modeling cognitive–emotional interaction mechanisms.
\section{Discussion And Limitations}
\subsection{Discussion}
1) {\tt{A New Paradigm for SD Detection.}} SD is a mild and reversible mental health condition that may lead to a range of emotional, cognitive, and somatic complications. Early detection of SD is crucial for providing appropriate interventions and can help patients return to a normal state. Without timely intervention, SD may progress to major depression, which is typically irreversible \cite{ref1}. Therefore, it is particularly important for early detection and intervention \cite{ref5}. EEG is among the most common modalities for mental stress measurement due to their noninvasive configuration, low cost, high mobility, and high temporal resolution \cite{ref6}. Unlike previous EEG generation studies, this work inspired by energy transformation processes observed in nature leverage the accessibility of rs-EEG to predict the rich, diagnostic information of ts-EEG. Similar to the work of Ghiasi et al. \cite{ref8}, who conducted SD detection based on rs-EEG, but the difference is that we adopted a task-guided perspective to propose a novel method for mining latent features from rs-EEG, effectively extracting features of rs-EEG. It is noteworthy that during training the model, we find that the predicted stress levels lack objective labels that correspond to the real-time state of the subjects, which severely restricts the model’s ability to learn effective features. We design a label conversion mechanism using Adolescent Life Events Scale filled by subjects for performing the supervised learning for our proposed framework.

2) {\tt{Power of Guided Feature Synthesis.}} The core innovation of our ReTBiLa framework is its ability to use ts-EEG as a guide to “unmask” latent, task-related features hidden within rs-EEG. To our knowledge, this is the first work to apply such a guided synthesis strategy for SD detection. Unlike existing studies that focus on evaluating SD using both rs-EEG and ts-EEG signals \cite{ref8}, we emphasize the importance of identifying latent task-related neural activity within rs-EEG signals, providing new perspectives and approaches for early detection of SD. The proposed ReTBiLa integrates two key modules: BDCD and WRFE. In the former, inspired by natural energy transformation processes \cite{ref9} and image style transfer techniques \cite{ref16}, we have designed a bidirectional decoupling strategy to disentangle latent task-related features from rs-EEG signals. Considering the high noise levels and complex distributions inherent in EEG signals, we adopted a Diffusion-TS model \cite{ref19} as the backbone network to leverage its advantages in stable modeling and signal generation. In the field of style transfer, diffusion models have been widely used to synthesize images with diverse stylistic representation. However, this idea has not yet been extended to EEG signal synthesis. More importantly, the diffusion strategies used in image style transfer cannot be directly applied to EEG data due to its unique characteristics. EEG signals contain substantial spontaneous neural activity and exhibit strong non-stationarity. As a result, conventional diffusion models struggle to reliably extract latent task-related features from rs-EEG, which limits their direct applicability in the EEG domain. In contrast, our approach leverages task-state guidance to uncover latent features within rs-EEG, thereby enabling more effective extraction of features related to SD. Building upon Diffusion-TS, it employs a bidirectional attention mechanism to decouple latent task-related features from rs-EEG, thereby reconstructing the corresponding ts-EEG signals.

3) {\tt{Capturing Spatial-Temporal features with Riemannian Manifold and Wavelet Convolution for SD Detection.}} The effectiveness of the WRFE module can be understood in light of the observed temporal and spatial characteristics of EEG signals. Temporal visualizations show that wavelet convolution preserves frequency-specific dynamics, capturing key phenomena such as $ \alpha $-blocking and enhanced $ \beta $ and $ \delta $ activity under varying cognitive and stress conditions. Spatial analyses further reveal asymmetric prefrontal channel importance patterns associated with executive control and emotional regulation. By jointly modeling these physiologically meaningful temporal and spatial features, WRFE provides a representation well aligned with cognitive–emotional interaction mechanisms. In contrast to image-based methods that rely on static representations \cite{ref43}, this formulation retains temporally information, which helps explain its improved classification performance. It is known that directly mapping EEG to Euclidean space disrupts its manifold structure, distorting spatial features and limiting model accuracy \cite{ref29}. In contrast, we leverages Riemannian manifolds to map EEG covariance matrices onto SPD matrices, preserving the intrinsic geometric structure and maintaining consistency with the spatial distribution of EEG signals. Similar to the method proposed by Zhang et al.\cite{ref44}, their study models the spatial structure and temporal dynamics of EEG signals in Riemannian manifolds and Euclidean space, respectively. However, unlike our method which implicitly encodes temporal variations of time series, our method explicitly performs time decomposition of EEG signals using wavelet convolution. Wavelet convolution can capture neural features closely related to cognitive and emotional states from the time perspective, while Riemannian manifold modeling characterizes functional connectivity patterns among different brain regions from the spatial perspective. By integrating these two complementary representations, the proposed method is able to extract more discriminative features from both temporal dynamics and spatial structures. It is worth noting that our proposed ReTBiLa is evaluated by calculating subject-level accuracy using majority voting theory \cite{ref25}, achieving an accuracy of 65\%. Similar to our method, Zaid et al. \cite{ref45} employ the theory to aggregate group-level of weight matrices in deep neural networks into layer-level decisions, thereby adaptively determining appropriate parameters for different network layers. In contrast, our method applies the theory to subject-level accuracy evaluation, which provides a more reasonable assessment framework for SD detection. Furthermore, in future work, we will adopt dynamic brain network modeling to capture the brain connectivity features of different individuals during temporal evolution in a more personalized manner, thereby further improving the adaptability and accuracy of cross-subject SD detection.
\subsection{Limitations}
Despite the significant progress achieved in this study, some aspects for further improvement still remain. Firstly, as a pioneering effort in applying rs-EEG signals for SD detection, our work was constrained by the lack of established baseline models and publicly available datasets for benchmarking. The creation of a dedicated rs-EEG SD dataset demands meticulously designed experimental protocols and substantial collaborative expert annotation. Consequently, our limited sample size may not adequately account for the broad biological variability across factors such as age, education, and ethnicity, potentially introducing detection bias. Our future work will therefore prioritize expanding our dataset and developing more robust, comprehensive evaluation metrics. Secondly, the current framework is not yet fully automated and involves a relatively complex pipeline. In future work, we plan to implement end-to-end detection framework via joint training, augmented with deep reinforcement learning to facilitate real-time, dynamic model optimization. Finally, our approach to feature fusion can be further refined. The method of directly concatenating multi-dimensional features, as employed by Zhang et al. \cite{ref46}, often fails to capture the intrinsic correlations between them. A more effective strategy, introduced by Li et al. \cite{ref47}, utilizes a cross-attention mechanism to model deep interactive relationships among heterogeneous features, significantly boosting the model’s representational power. Building on this, and recognizing the unequal contribution of different features, we intend to develop an adaptive attention fusion mechanism. This will allow for more precise and selective feature integration by dynamically weighting the contribution of each feature based on its relevance to the task.
\section{Conclusion}
In this article, we presented ReTBiLa, a novel multiclass classification framework for the early detection of SD. Inspired by natural energy transformation processes, we explored the relationship between rs-EEG and ts-EEG to fully exploit the latent features within rs-EEG signals, thereby improving the accuracy and efficiency of SD detection. From the perspective of energy transformation, we drew an analogy between rs-EEG and ts-EEG: a leopard detecting its prey and preparing to pounce represents a resting state, while the subsequent chase represents a task state. Based on this analogy, we proposed a task-state-guided approach that extracts latent task-related features from rs-EEG and reconstructs the corresponding ts-EEG signals for SD detection. Consequently, we designed the ReTBiLa model, comprising two modules: the BDCD module, which leverages ts-EEG to guide the extraction of latent features from rs-EEG, and the WRFE module, which captures temporal and spatial characteristics from the reconstructed ts-EEG. The framework was evaluated on three datasets (two private, one public) for a four-class classification task. ReTBiLa demonstrated superior generalization ability and effectiveness compared to SOTAs, achieving an accuracy of 52.9\% on private dataset. An ablation study confirmed the effectiveness of each component in ReTBiLa, validating its capacity to capture latent features from rs-EEG and extract spatial-temporal dependencies from the generated ts-EEG. We further provided a qualitative analysis to affirm the accuracy and effectiveness of each component in feature extraction.

%

\newpage

\vfill

\end{document}